\pdfoutput=1
\documentclass{article}

\usepackage{arxiv}

\usepackage[utf8]{inputenc} 
\usepackage[T1]{fontenc}    
\usepackage{amsmath, amssymb, amsfonts, bm}
\usepackage{graphicx}
\usepackage{booktabs}       
\usepackage{tabularx}
\usepackage{multirow}
\usepackage{nicefrac}       
\usepackage{microtype}      
\usepackage{cite}
\usepackage{url}            
\usepackage{hyperref}       

\providecommand{\R}{{\mathbb{R}}}
\providecommand{\Sbb}{{\mathbb{S}}}
\providecommand{\Ebb}{{\mathbb{E}}}

\providecommand{\Ccal}{{\mathcal{C}}}
\providecommand{\Ecal}{{\mathcal{E}}}
\providecommand{\Xcal}{{\mathcal{X}}}
\providecommand{\Acal}{{\mathcal{A}}}
\providecommand{\Lcal}{{\mathcal{L}}}
\providecommand{\Softmax}{{\mathrm{Softmax}}}
\ifdefined\simop\else\DeclareMathOperator{\simop}{sim}\fi
\ifdefined\Var\else\DeclareMathOperator{\Var}{Var}\fi
\ifdefined\Corr\else\DeclareMathOperator{\Corr}{Corr}\fi

\newcommand{\ct}{\bm{c}_t}
\newcommand{\chat}{\hat{\bm{c}}_t}

\newcommand{\zbase}{\bm{z}_t^{{\mathrm{base}}}}
\newcommand{\zsteered}{\tilde{\bm{z}}_t}
\newcommand{\pt}{\bm{p}_t}
\newcommand{\wt}{w_{L_0+t}}
\newcommand{\vocab}{{\mathcal{V}}}
\newcommand{\simplex}{\Delta^{|\vocab|-1}}
\newcommand{\kvec}{\bm{k}}
\newcommand{\Ut}{U_t}
\newcommand{\GU}{G(U_t)}
\newcommand{\Sk}{\bm{S}_{\bm{k}}}
\newcommand{\Uminus}{U_-}
\newcommand{\Uplus}{U_+}
\newcommand{\Kfisher}{K_{\bm{k}}(t)}
\newcommand{\Mfisher}{M_{{\mathrm{Fisher}}}(t)}
\newcommand{\Kwall}{K_{{\mathrm{wall}}}}
\newcommand{\Sattn}[1][\ell]{S_{{\mathrm{attn}}}^{(#1)}}
\newcommand{\Vq}{V_q(t)}
\newcommand{\ek}{\bm{e}_k}
\newcommand{\Tsamp}{T_{{\mathrm{samp}}}}

\title{Temporal Dynamics of Semantic Lenia: From Autoregressive Senescence in Large Language Models to Certified Positive-Entropy Invariant Subsystems}

\date{}

\author{%
\href{https://orcid.org/0009-0007-1574-7421}{\includegraphics[scale=0.06]{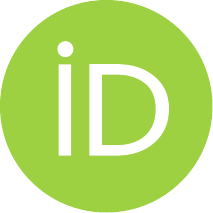}\hspace{1mm}Yoshihiko Kayama}\thanks{Corresponding author.}\\
Media and Information\\
BAIKA Women's University\\
2-19-5, Ibaraki, Osaka, 567-8578, Japan\\
\texttt{kayama@baika.ac.jp}
\And
\href{https://orcid.org/0009-0001-7097-229X}{\includegraphics[scale=0.06]{orcid.pdf}\hspace{1mm}Kojiro Hata}\\
Business Administration\\
Otemae University\\
6-42, Nishinomiya, Hyogo, 662-8552, Japan\\
\texttt{k-hata@otemae.ac.jp}
}

\renewcommand{\shorttitle}{Temporal Dynamics of Semantic Lenia}
\renewcommand{\headeright}{AROB 2027 Preprint}
\renewcommand{\undertitle}{Author Preprint --- AROB 2027 (32nd International Symposium on Artificial Life and Robotics)}

\hypersetup{
pdftitle={Temporal Dynamics of Semantic Lenia: From Autoregressive Senescence in Large Language Models to Certified Positive-Entropy Invariant Subsystems},
pdfsubject={cs.CL, cs.AI, nlin.CD},
pdfauthor={Yoshihiko Kayama, Kojiro Hata},
pdfkeywords={Semantic Lenia, Large Language Models, Autoregressive Senescence, Positive-Entropy Invariant Subsystems, Fisher Information Metric, Homeostatic Orbits},
colorlinks=true,
linkcolor=blue,
citecolor=blue,
urlcolor=blue
}

\begin{document}
\maketitle

\begin{abstract}
During long-horizon LLM text generation with growing key-value (KV) contexts, decoding dynamics often degrade into repetition. Inspired by Lenia, Semantic Lenia steers logits via closed-loop unimodal feedback combining target attraction with an upper repulsive ceiling. We study its dynamics in three stages. First, in single-prompt runs up to 800 tokens on Llama-3.1-8B (FP16) and Llama-3.1-70B (4-bit NF4), normalized terminal attention entropy declined in 70B while both models showed intermittent Fisher sensitivity drops (\textit{autoregressive senescence}). Repulsive ceilings delayed long-window 4-gram repetition by $3.0\times$--$5.5\times$ and lowered common-horizon median statistical inertia in $3/6$ seed-42 comparisons, whereas excess repulsion caused alternation and late repeats persisted. Second, on a 3-role autonomous field decoupled from KV-cache growth, interval arithmetic certifies a chaotic horseshoe (topological entropy $\ge \ln 2$), whereas removing repulsion forces fixed-point convergence. Under fixed-context BF16 recurrence (16 seeds, two tasks), repulsion raised field perturbation growth and upper-tail twin separation without significantly raising late-mean separation; an exact real-valued coupled model certifies a compact forward-invariant subsystem with topological entropy $\ge \ln 2$. Third, a one-step heuristic reproduces the upward shift of required coupling strength in 70B and points to intermediate-layer residual control.
\end{abstract}


\section{Introduction}
Sustaining long-horizon text generation in large language models (LLMs) without inducing syntactic breakdown or repetitive degeneration \cite{holtzman2020} is a central problem connecting artificial life (ALife) and nonlinear dynamical systems. As discussed in ALife studies of generative AI \cite{dorin2023have, nisioti2024text}, LLMs couple continuous internal representations with discrete symbolic emissions. This hybrid structure raises the question of whether learned semantic spaces can support persistent, feedback-regulated organization similar to continuous cellular automata such as Lenia and Flow-Lenia \cite{chan2019lenia, plantec2025flow}. Existing decoding-time and representation-steering methods \cite{liu2021dexperts, krause2021gedi, su2025activation, DoEtAl2025} adapt token probabilities using auxiliary models, episodic memory, or fixed directional vectors, without state-dependent sign reversal along a target-similarity coordinate. Unregulated positive logit bias can drive generation into \textit{limit-cycle degeneracy} (operational verbatim token repetition, not a strict continuous limit cycle) or shift trajectories outside the pre-trained syntactic manifold.

In a companion study \cite{kayama2026phase1}, we introduced \textit{Semantic Lenia}, a closed-loop logit-level feedback controller. By modulating output logits with a unimodal growth function $\GU$ of normalized cosine similarity $\Ut$ to a target centroid, it sustains bounded, non-repeating trajectories along a structured boundary zone (the \textit{Habitable Ridge}). Over $80\text{--}150$ tokens, these trajectories maintain deep metaphorical alignment (Phenotypic State~2a).

However, two temporal dynamics questions remain open:
\begin{enumerate}
\item \textbf{Long-Horizon Autoregressive Evolution ($>600$ tokens):} Standard Transformer decoding appends every emitted token to the key-value (KV) cache \cite{xiao2024}. How do trajectories evolve up to $T_{\max} = 800$ tokens, and how does local repulsion ($\GU < 0$) regulate late-horizon degeneration?
\item \textbf{Mathematical Attractor Certification:} Because KV-cache expansion alters state dimensionality at every step, does Semantic Lenia admit a rigorously certified chaotic invariant subsystem once context growth is decoupled, or are its fluctuations merely finite-horizon transients?
\end{enumerate}

We address both questions in three stages: (i)~\textit{Observation:} 800-token logit baselines and repulsion ablations identify terminal-boundary limits (Section~3); (ii)~\textit{Certification and Bridge:} interval arithmetic certifies a chaotic Cantor subsystem on a fixed-dimension autonomous field (Section~4), and fixed-context latent recurrence (\texttt{use\_cache=False}) links it to the LLM (Section~5); and (iii)~\textit{Scaling Prediction:} a heuristic for reference coupling strength $\alpha^*$ (Section~6) points to intermediate-layer residual control (Section~7).

\section{Model Formulation and Notation}
\subsection{Closed-Loop Logit Dynamics}
Consider an autoregressive Transformer with discrete vocabulary $\vocab$ of size $|\vocab|$, hidden dimension $D$, and $L$ layers. Given an initial prompt $w_{1:L_0}$ of length $L_0$, at generation step $t \in \{1, \dots, T_{\max}\}$ the model processes the current prefix $w_{1:L_0+t-1}$ (KV-cache length $L_{{\mathrm{kv}}} = L_0 + t - 1$) and outputs $\ct \in \R^{D}$, the last-token post-LayerNorm (final RMSNorm) hidden state preceding the untied output projection $\bm{W}_{{\mathrm{out}}} \in \R^{|\vocab| \times D}$ (\texttt{lm\_head}). Its unit direction on the hypersphere $\Sbb^{D-1} = \{\bm{x}\in\R^D : \|\bm{x}\|_2 = 1\}$ is $\chat = \ct / \|\ct\|_2$, and the unsteered base logit vector in logit space is $\zbase = \bm{W}_{{\mathrm{out}}} \ct \in \R^{|\vocab|}$. Each closed-loop step follows:
\begin{equation}
\begin{split}
\ct &\xrightarrow{{\mathrm{LLM}}} \zbase \xrightarrow{+\alpha \GU \Sk} \zsteered \\
    &\xrightarrow{\Softmax} \pt \xrightarrow{{\mathrm{Sample}}} \wt \xrightarrow{{\mathrm{Concat/Fwd}}} \bm{c}_{t+1},
\end{split}
\label{eq:closed_loop}
\end{equation}
where $\zsteered \in \R^{|\vocab|}$ is the steered logit vector ($\alpha \ge 0$, $\Sk$ defined below), $\pt \in \simplex$ lies on the $(|\vocab|-1)$-simplex, and $\wt \in \vocab$ is the sampled token.

Let $\bm{W}_{{\mathrm{out}}} = [\bm{W}_1, \dots, \bm{W}_{|\vocab|}]^\top$ have rows $\bm{W}_i \in \R^D$ with unit directions $\hat{\bm{w}}_i = \bm{W}_i / \|\bm{W}_i\|_2 \in \Sbb^{D-1}$. For a target concept set $\Ccal = \{w^{(1)}, \dots, w^{(m)}\}$, let $i(w) \in \{1, \dots, |\vocab|\}$ denote the unique single-token ID of \texttt{" " + w} (\texttt{add\_special\_tokens=False}, verified single-token for all $w \in \Ccal$), and $\bm{v}_w = \hat{\bm{w}}_{i(w)}$ its unit output embedding. Normalizing each target vector individually before averaging prevents bias from unequal row norms; the target centroid $\kvec \in \Sbb^{D-1}$ and vocabulary similarity vector $\Sk \in \R^{|\vocab|}$ are:
\begin{align}
\bar{\kvec} &= \frac{1}{|\Ccal|}\sum_{w \in \Ccal} \bm{v}_w, \quad \kvec = \frac{\bar{\kvec}}{\|\bar{\kvec}\|_2}, \label{eq:target_centroid} \\
\Sk &= [\hat{\bm{w}}_1^\top \kvec, \dots, \hat{\bm{w}}_{|\vocab|}^\top \kvec]^\top. \label{eq:sim_vec}
\end{align}
At step $t$, the \textit{normalized semantic similarity} $\Ut \in [0, 1]$ is defined via cosine similarity $\simop(\bm{a}, \bm{b}) = (\bm{a}^\top \bm{b})/(\|\bm{a}\|_2 \|\bm{b}\|_2)$:
\begin{equation}
\Ut = \frac{\simop(\ct, \kvec) + 1}{2} = \frac{\chat^\top \kvec + 1}{2}.
\label{eq:ut_def}
\end{equation}
The unimodal growth function $\GU \in [-1, 1]$ with lower cutoff is:
\begin{equation}
\GU = \begin{cases}
0, & \Ut < \mu - \delta_G, \\
2 \exp\!\left(-\dfrac{(\Ut - \mu)^2}{2\sigma^2}\right) - 1, & \Ut \ge \mu - \delta_G,
\end{cases}
\label{eq:growth_fn}
\end{equation}
where peak center $\mu \in (0, 1)$, width $\sigma > 0$, and half-width $\delta_G = \sigma \sqrt{2\ln 2} \approx 1.1774\sigma$ set the lower cutoff $\Uminus = \mu - \delta_G$ and upper zero-crossing (repulsion ceiling) $\Uplus = \mu + \delta_G$. The logit update equation and softmax projection are:
\begin{align}
\zsteered &= \zbase + \alpha \GU \Sk, \label{eq:logit_update} \\
\pt &= \Softmax(\zsteered / \Tsamp) \in \simplex, \label{eq:softmax_proj}
\end{align}
with coupling strength $\alpha \ge 0$ and pure temperature sampling at $\Tsamp = 0.8$ (no top-$k$, top-$p$, or repetition penalty).

\subsection{Effective Control Barrier and Fisher Sensitivity}
Without external feedback, unsteered autoregressive decoding acts as a non-equilibrium dissipative medium in which syntactic preferences concentrate probability mass onto narrow token sets. Under Eq.~(\ref{eq:logit_update}), we quantify the step-wise distributional shift by the Kullback--Leibler (KL) divergence $W_t = D_{{\mathrm{KL}}}(\bm{p}_t^{{\mathrm{base}}} \parallel \pt) \ge 0$ from the unsteered distribution $\bm{p}_t^{{\mathrm{base}}} = \Softmax(\zbase / \Tsamp)$. Separately, the signed feedback law corresponds to a scalar potential ($-V_{{\mathrm{lenia}}}'(U) = \alpha G(U)$):
\begin{equation}
V_{{\mathrm{lenia}}}(U) = -\alpha \int_{\Uminus}^{U} G(u)\,du.
\label{eq:potential}
\end{equation}
For $\Ut \in (\Uminus, \Uplus)$, $\GU > 0$ drives target-aligned motion while $G'(\Ut) < 0$ on $(\mu, \Uplus)$ provides local regulation. Above the ceiling $\Ut > \Uplus$ ($\GU < 0$), $V_{{\mathrm{lenia}}}(U)$ forms an upward repulsive barrier with linear stiffness at $\Uplus$:
\begin{equation}
\Kwall \equiv -\alpha G'(\Uplus) = \frac{\alpha \sqrt{2\ln 2}}{\sigma},
\label{eq:kwall}
\end{equation}
which restrains outward excursions toward $\Ut \le \Uplus$.

To quantify simplex sensitivity under KV-cache growth, we use pullback Fisher information \cite{amari2016} along $\Sk$:
\begin{align}
\Kfisher &= \frac{1}{\Tsamp^2} \Var_{\pt}(\Sk), \label{eq:fisher_sens} \\
\Mfisher &\equiv \frac{1}{\Kfisher}, \label{eq:fisher_mass}
\end{align}
defining \textit{directional Fisher sensitivity} $\Kfisher \ge 0$ (variance of entries of $\Sk$ under $\pt$) and its reciprocal \textit{statistical inertia} $\Mfisher$. We also log inverse token probability $q_t = 1/p_t(\wt)$, its 33-step rolling sample variance $\Vq$, and normalized head-averaged final-layer attention entropy $\Sattn[L](t)/\ln L_{{\mathrm{kv}}}$. During repeated high-probability emissions, $\Vq$ can become small, while $\Kfisher$ becomes small (and $\Mfisher$ large) whenever probable tokens share similar scores along $\Sk$.

\subsection{Instrumental Precision Bounds and Reproducibility}
Deterministic cuDNN verification on Meta-Llama-3.1-8B \cite{llama3_2024} (hereafter Llama-3.1-8B; FP16, \texttt{use\_cache=True}) confirmed $40/40$ bitwise reproducibility; incremental KV caching vs.\ full-prefix recomputation yielded a bounded hidden-state relative difference $\varepsilon_{{\mathrm{rel}}} \le 0.47\%$ ($|\delta U_t| \le \varepsilon_{{\mathrm{rel}}}/2 \approx 0.0024$; max logit difference $0.035$). This $0.47\%$ bound applies to the tested 8B FP16 prefixes as a numerical reference (not separately audited for 70B NF4); all Section~3 runs used identical GPU hardware (\texttt{use\_cache=True}).

\section{Autoregressive Senescence and 800-Token Repulsion Ablation}

\begin{table}[htbp]
\centering
\caption{Evolution of Unsteered Baseline Dynamics across 800 Tokens ($\alpha = 0$, Logit Space, seed $42$, $\Tsamp=0.8$). Llama-3.1-8B runs in FP16; Llama-3.1-70B runs in 4-bit NF4 quantization (FP16 compute) and terminates naturally via EOS at step $671$ ($^*n=71$ in $W_4$).}
\label{tab:baselines_p1}
\footnotesize
\setlength{\tabcolsep}{4.5pt}
\renewcommand{\arraystretch}{1.05}
\resizebox{\textwidth}{!}{%
\begin{tabular}{llcccccl}
\toprule
\shortstack[l]{\textbf{Model}\\\textbf{Substrate}} & \textbf{Metric} & $\mathbf{W_1 (1\text{--}150)}$ & $\mathbf{W_2 (151\text{--}400)}$ & $\mathbf{W_3 (401\text{--}600)}$ & $\mathbf{W_4 (601\text{--}800)}$ & \shortstack{\textbf{Lag-1 $r_1$}\\\textbf{($W_1$ / All)}} & \shortstack[l]{\textbf{Long-Horizon Behavior}} \\
\midrule
\multirow{4}{*}{\shortstack[l]{\textbf{Llama-3.1-8B}\\(FP16)}}
 & $\langle \Ut \rangle \pm \mathrm{SD}$ & $0.4927 \pm 0.0162$ & $0.4918 \pm 0.0146$ & $0.4915 \pm 0.0147$ & $0.4935 \pm 0.0122$ & \multirow{4}{*}{$0.420$ / $0.496$} & Stationary center $\mu_0 \approx 0.492$ \\
 & $\Sattn[L]/\ln L_{{\mathrm{kv}}}$ & $0.260$ & $0.265$ & $0.289$ & $0.302$ & & Stable terminal attention entropy \\
 & $\Kfisher$ (mean) & $0.000251$ & $0.000223$ & $0.000234$ & $0.000161$ & & Mean sensitivity decay ($-35.8\%$) \\
 & $\Vq$ (median) & $6{,}534.2$ & $14{,}773.2$ & $4{,}381.1$ & $3{,}505.4$ & & Sustained non-repetitive exploration \\
\midrule
\multirow{4}{*}{\shortstack[l]{\textbf{Llama-3.1-70B}\\(4-bit NF4)}}
 & $\langle \Ut \rangle \pm \mathrm{SD}$ & $0.5003 \pm \mathbf{0.0061}$ & $0.4985 \pm 0.0068$ & $0.5009 \pm 0.0087$ & $\mathbf{0.5033 \pm 0.0133}^*$ & \multirow{4}{*}{$0.191$ / $0.253$} & $2.65\times$ tighter confinement; upward drift \\
 & $\Sattn[L]/\ln L_{{\mathrm{kv}}}$ & $\mathbf{0.347}$ & $0.312$ & $0.289$ & $\mathbf{0.270}^*$ & & Normalized decline ($-22.2\%$; raw $1.47\to1.74$) \\
 & $\Kfisher$ (mean) & $0.000256$ & $0.000219$ & $0.000210$ & $0.000250^*$ & & Intermittent collapses ($112$ steps $< 10^{-5}$) \\
 & $\Vq$ (median) & $351{,}475.9$ & $4{,}817.2$ & $10{,}331.7$ & $16{,}730.2^*$ & & Natural EOS termination at step $671$ \\
\bottomrule
\end{tabular}%
}
\end{table}

\subsection{Autoregressive Senescence in Unsteered Baselines}
We evaluated 800-token unsteered baselines ($\alpha = 0$, seed $42$, $\Tsamp=0.8$, without EOS masking) on Llama-3.1-8B (FP16; $D=4096, L=32$) and Meta-Llama-3.1-70B (Llama-3.1-70B; 4-bit NF4 quantization with FP16 compute \cite{dettmers2023qlora}; $D=8192, L=80$) \cite{llama3_2024} using the single-token \textit{happy-computer} benchmark of \cite{kayama2026phase1} (prompt \textit{``The secret to a happy life is a lot like''}, $L_0 = 11$ tokens; $\Ccal = \{\text{Computer, Device, Memory, Algorithm, Data}\}$). Table~\ref{tab:baselines_p1} summarizes four temporal windows: $W_1$ ($1\text{--}150$), $W_2$ ($151\text{--}400$), $W_3$ ($401\text{--}600$), and $W_4$ ($601\text{--}800$).

Table~\ref{tab:baselines_p1} reports window means $\langle \Ut \rangle$ and baseline $W_1$ moments ($\mu_0$, SD $\sigma_0$, lag-1 autocorrelation $r_1$). In $W_1$, 70B exhibits $2.65\times$ smaller fluctuation amplitude ($\sigma_0 = 0.0061$ vs.\ $0.0162$ in 8B) around $\mu_0 = 0.5003$ and faster one-step relaxation ($1 - r_1 = 0.809$ vs.\ $0.580$), indicating tighter confinement. During growing-context decoding \cite{xiao2024}, 8B stays stationary ($\mu_0 \approx 0.492$) while raw terminal attention entropy rises ($1.10 \to 1.98$ nats, $W_1 \to W_4$; normalized $\Sattn[L]/\ln L_{{\mathrm{kv}}}: 0.260 \to 0.302$) and mean $\Kfisher$ falls by $35.8\%$ ($121/800$ steps $< 10^{-5}$, min $1.11 \times 10^{-9}$). By contrast, the modest raw entropy rise in 70B ($1.47 \to 1.74$ nats, $W_1 \to W_4$, $n=71$ before EOS) grows more slowly than $\ln L_{{\mathrm{kv}}}$, producing a monotonic $22.2\%$ decline in normalized entropy ($0.347 \to 0.270$), alongside upward drift ($\langle \Ut \rangle \to 0.5033$) and intermittent sensitivity drops ($112/671$ steps $< 10^{-5}$, min $2.46 \times 10^{-9}$, returning to $0.000250$ in $W_4$). A supplementary 5-seed Llama-3.1-8B control (4-bit NF4 vs.\ FP16; archived in tag \texttt{v3.0}) showed no large NF4 reduction in $W_1$ $\sigma_0$ ($0.0133$ vs.\ $0.0138$, paired $p = 0.67$, not an equivalence test) and higher $W_4$ normalized attention entropy ($0.362$, $n=3$ vs.\ $0.306$, $n=4$), though capacity and quantization remain only partially separated. Under positive steering, intermittent sensitivity drops coincide with loop trapping \cite{holtzman2020}. We refer to this observed late-horizon loss of dynamical responsiveness descriptively as \textit{autoregressive senescence}, without claiming a universal law.

\subsection{800-Token Paired Repulsion Ablation in Logit Space}
\begin{figure}[htbp]
\centering
\includegraphics[width=0.95\textwidth]{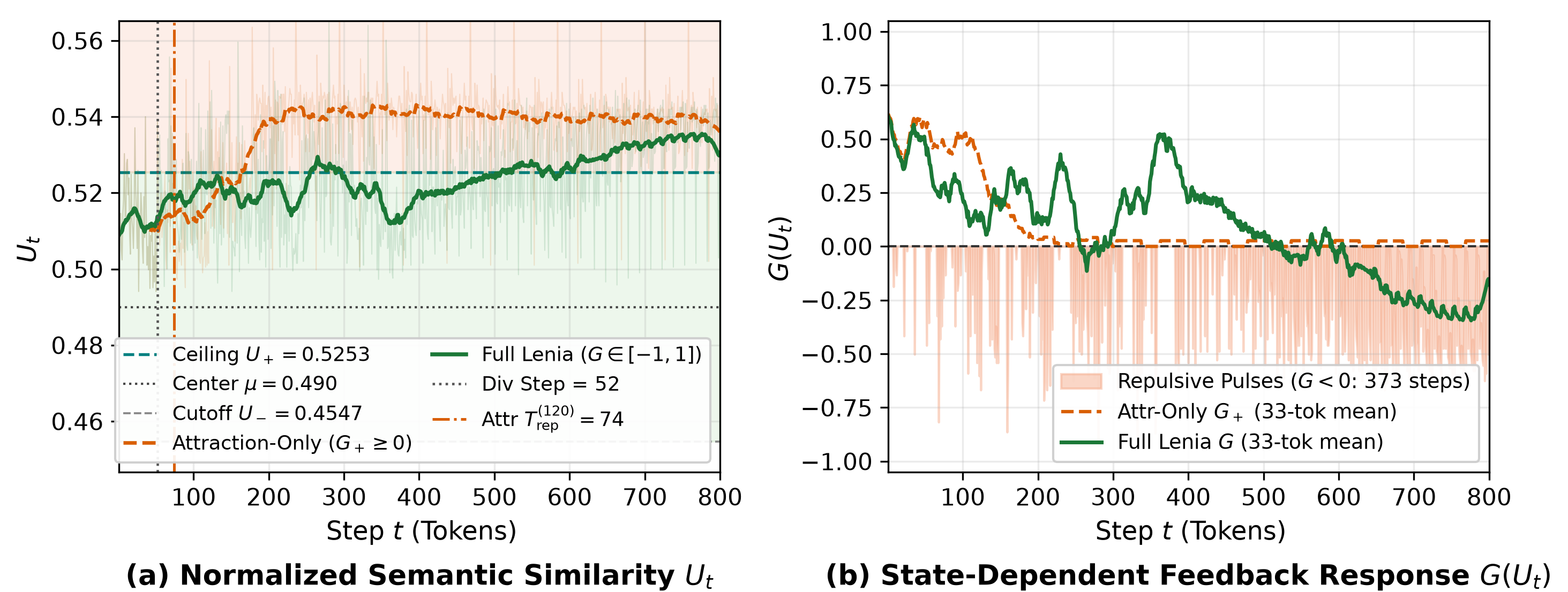}
\caption{\textbf{800-token paired repulsion ablation in Llama-3.1-70B} (4-bit NF4, $\alpha = 30.0$, $\mu = 0.490$, $\sigma = 0.030$, $\Uplus = 0.5253$). \textbf{(a)} Instantaneous $\Ut$ (faint) and 33-token rolling mean (bold). Token prefixes and $\Ut$ match through step $51$ ($\text{Div Step} = 52$; next-token distributions already differ under negative feedback from step $8$). The \textbf{Full Lenia} (solid green) rolling mean stays below the \textbf{Attraction-Only} plateau ($\approx 0.540$) through mid-horizon before rising to $0.5355$ ($t=776$; $0.5305$ at $t=800$). \textbf{(b)} 33-token rolling feedback $\GU$ (curves) and repulsive pulses ($\GU < 0$, pink bars, $373$ steps) vs.\ non-negative truncation in \textbf{Attraction-Only} (dashed orange).}
\label{fig:ablation_traj}
\end{figure}

\begin{figure}[htbp]
\centering
\includegraphics[width=0.95\textwidth]{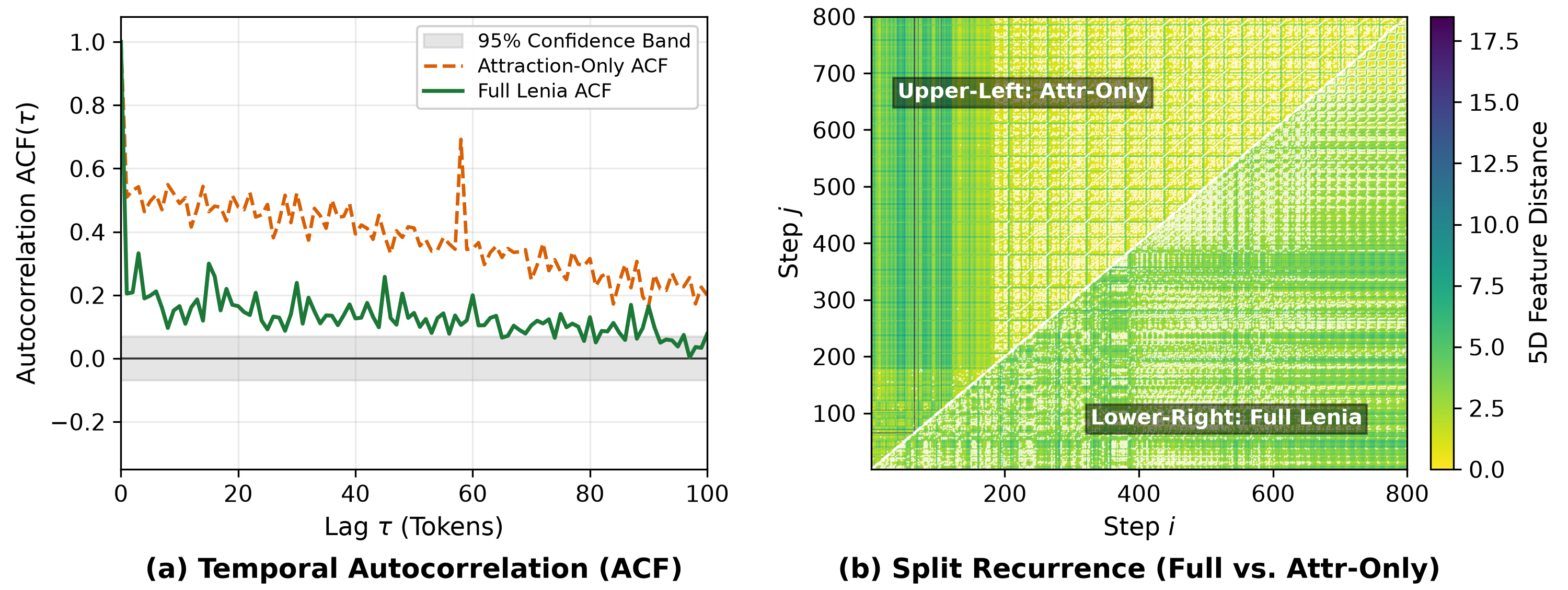}
\caption{\textbf{Autocorrelation and split recurrence diagnostics at $(\mu, \sigma) = (0.490, 0.030)$ in Llama-3.1-70B.} \textbf{(a)} Autocorrelation $\mathrm{ACF}(\tau)$ of $\Ut$ at lag $\tau$ with $95\%$ white-noise band ($\pm 1.96/\sqrt{N}$); Attraction-Only peaks at $\tau = 58$ ($\mathrm{ACF}=0.692$). \textbf{(b)} Split Euclidean distance matrix of per-arm standardized $[\Ut, U_{t-1}, U_{t-2}, \GU, \ln q_t]^\top$ with 10th-percentile recurrence contours (white). \textbf{Upper-Left} (\textbf{Attraction-Only}): stripes from $T_{{\mathrm{rep}}}^{(120)} = 74$; \textbf{Lower-Right} (\textbf{Full Lenia}): detector onset at $t=404$, 15-token loop from $t=642$ (representative delay case; see Table~\ref{tab:ablation_p1} for 70B $(0.495, 0.025)$).}
\label{fig:ablation_rec}
\end{figure}

To examine how repulsion ($\GU < 0$ for $\Ut > \Uplus$) affects long-horizon decoding on the same prompt and seed ($42$), we ran paired 800-token ablations comparing \textbf{Full Lenia} ($G \in [-1, 1]$) and \textbf{Attraction-Only} ($G_+ = \max(0, G) \in [0, 1]$) across six representative $(\mu, \sigma)$ pairs. Detector onset $T_{{\mathrm{rep}}}^{(w)}$ ($w \in \{40, 120\}$) locates the earliest sliding window ($t \ge 50$) reaching 4-gram repetition fraction $\mathrm{rep}_4 = 1 - |\text{unique 4-grams}|/|\text{total 4-grams}| \ge 0.35$ ($w=120$) or $0.50$ ($w=40$) and backtracks to the second occurrence of its first repeated 4-gram (preceding the crossing step); runs without detection are marked \texttt{ND}. Table~\ref{tab:ablation_p1} and Figures~\ref{fig:ablation_traj}--\ref{fig:ablation_rec} report outcomes, including split recurrence diagnostics \cite{marwan2007} on per-arm standardized $\bm{\phi}_t = [\Ut, U_{t-1}, U_{t-2}, \GU, \ln q_t]^\top$.

\begin{table}[htbp]
\centering
\caption{800-Token Paired Repulsion Ablation in Logit Space (Full Lenia vs.\ Attraction-Only) on Llama-3.1-8B (FP16, $\alpha=15$) and Llama-3.1-70B (4-bit NF4, $\alpha=30$, seed $42$). \textit{Div Step}: first token divergence step; $T_{{\mathrm{rep}}}^{(120)}$, $T_{{\mathrm{rep}}}^{(40)}$: 120- and 40-token 4-gram repetition onsets.}
\label{tab:ablation_p1}
\footnotesize
\setlength{\tabcolsep}{3.8pt}
\renewcommand{\arraystretch}{1.05}
\resizebox{\textwidth}{!}{%
\begin{tabular}{llcccccp{7.8cm}}
\toprule
\textbf{Scale} & \shortstack{\textbf{Coordinate}\\\textbf{$(\mu, \sigma)$}} & \shortstack{\textbf{Ceiling}\\\textbf{$\Uplus$}} & \shortstack{\textbf{Div}\\\textbf{Step}} & \shortstack{\textbf{Repulse}\\\textbf{Steps}} & \shortstack{\textbf{Long-Loop}\\$T_{{\mathrm{rep}}}^{(120)}$\textbf{(Full / Attr)}} & \shortstack{\textbf{Short-Loop}\\$T_{{\mathrm{rep}}}^{(40)}$\textbf{(Full / Attr)}} & \shortstack{\textbf{Trajectory Behavior \& Outcome}\\\textbf{(Full vs.\ Attr)}} \\
\midrule
\multirow{5}{*}{\shortstack[l]{\textbf{8B}\\(FP16,\\$\alpha=15$)}} 
 & \texttt{(0.500, 0.045)} & $0.5530$ & $65$ & $251$ & $\mathbf{748}$ / $248$ & ND ($795^*$) / ND & \textbf{Full:} Metaphorical narrative; $251$ pulses ($\mathbf{3.0\times}$ delay; EOS $795$). \textbf{Attr:} List loop ($t=248$). \\
\cmidrule(lr){2-8}
 & \texttt{(0.520, 0.040)} & $0.5671$ & $93$ & $55$ & $113$ / $148$ & \textbf{ND} / $159$ & \textbf{Full:} Avoids short-window lock ($800$ steps); earlier $T_{{\mathrm{rep}}}^{(120)}$. \textbf{Attr:} Single-word loop ($t=159$). \\
\cmidrule(lr){2-8}
 & \texttt{(0.525, 0.050)} & $0.5839$ & None & $2$ & $191$ / $191$ & $196$ / $196$ & \textbf{Both:} High ceiling ($2$ pulses); identical token collapse ($t=191\text{--}196$). \\
\midrule
\multirow{5}{*}{\shortstack[l]{\textbf{70B}\\(4-bit NF4,\\$\alpha=30$)}} 
 & \texttt{(0.490, 0.030)} & $\mathbf{0.5253}$ & $52$ & $373$ & $\mathbf{404}$ / $74$ & $642$ / ND$^\dagger$ & \textbf{Full:} Metaphor shift at $52$ ($\mathbf{5.5\times}$ delay); late 15-token loop ($t=642$). \textbf{Attr:} 58-token loop ($t=74$). \\
\cmidrule(lr){2-8}
 & \texttt{(0.500, 0.015)} & $\mathbf{0.5177}$ & $8$ & $437$ & $\mathbf{619}$ / $151$ & \textbf{ND} ($671^*$) / ND$^\dagger$ & \textbf{Full:} $437$ pulses sustain continuation ($\mathbf{4.1\times}$ delay; EOS $671$). \textbf{Attr:} 58-token loop ($t=151$). \\
\cmidrule(lr){2-8}
 & \texttt{(0.495, 0.025)} & $\mathbf{0.5244}$ & $52$ & $573$ & $229$ / ND & $460$ / ND & \textbf{Full:} Excess repulsion ($t \ge 229$ med.\ $G=-0.71$) causes alternation. \textbf{Attr:} Coherent ($311$ pos.\ steps). \\
\bottomrule
\multicolumn{8}{l}{\scriptsize ND: not detected within 800 tokens ($^*$natural EOS at step 795 or 671 prior to detection; $^\dagger$58-token loop exceeds 40-token window).}
\end{tabular}%
}
\end{table}

Figures~\ref{fig:ablation_traj}--\ref{fig:ablation_rec} and Table~\ref{tab:ablation_p1} show three patterns:
\begin{enumerate}
\item \textbf{Trajectory Divergence and Inertia Suppression:} At 70B $(0.490, 0.030)$, token prefixes match through step $51$. After negative pulses begin at step $8$ ($U_8 = 0.5303 > \Uplus$, $G = -0.19$), outputs diverge at step $52$ ($T_{{\mathrm{rep}}}^{(120)} = 404$ vs.\ $74$, $5.5\times$ delay; Attraction-Only loops at $\tau=58$, $\mathrm{ACF}=0.692$). Across $t \in [74, 404]$, Full Lenia raises mean KL shift $\bar{W}$ ($0.361$ vs.\ $0.127$ nats; $0.196$ vs.\ $0.073$ over $1\text{--}800$) and lowers median statistical inertia $\Mfisher$ by $\mathbf{105\times}$ ($5{,}692$ vs.\ $599{,}056$; $43\times$ over $1\text{--}800$: $37{,}985$ vs.\ $1.62 \times 10^6$).
\item \textbf{Barrier Restraint and Late-Horizon Limits:} At 70B $(0.490, 0.030)$, repulsion holds the 33-token rolling mean of $\Ut$ below the Attraction-Only plateau ($\approx 0.540$) through $t=600$, yet a 15-token repeat appeared at $t=642$ (top-right diagonal corner, Lower-Right triangle, Figure~\ref{fig:ablation_rec}(b)); isolating context-length effects requires controlled-context ablations. Over common observed horizons $1\text{--}\min(n_{\mathrm{full}}, n_{\mathrm{attr}})$ (observed lengths $n_{\mathrm{full}}, n_{\mathrm{attr}}$), $\Mfisher$ median reductions are $60\times$ at 70B $(0.500, 0.015)$ (steps $1\text{--}671$; $75\times$ on $[151, 619]$, $80\times$ unaligned; $T_{{\mathrm{rep}}}^{(120)}$ $4.1\times$ delay; common-horizon $\bar{W}=0.177$ vs.\ $0.083$) and $16\times$ at 8B $(0.500, 0.045)$ (steps $1\text{--}795$; $47\times$ on $[248, 748]$, $17\times$ unaligned; $3.0\times$ delay; $\bar{W}=0.163$ vs.\ $0.096$). At 8B $(0.520, 0.040)$, repulsion avoids short-window locks (ND vs.\ $159$) while triggering $T_{{\mathrm{rep}}}^{(120)}$ earlier ($113$ vs.\ $148$); at 8B $(0.525, 0.050)$ ($\Uplus = 0.5839$, $2$ pulses), both arms collapse identically ($t = 191\text{--}196$).
\item \textbf{Joint Parameter Sensitivity:} Shifting $(\mu, \sigma)$ from $(0.490, 0.030)$ to $(0.495, 0.025)$ at nearly fixed ceiling ($\Uplus = 0.5253$ vs.\ $0.5244$) raises $\Kwall$ from $1{,}177$ to $1{,}413$ and drives $\GU$ negative on 573 steps ($t \ge 229$: mean $-0.51$, median $-0.71$, min $-0.95$), causing binary alternation after $t = 229$, whereas Attraction-Only receives 311 positive pulses (mean $G_+ = 0.194$) and remains coherent.
\end{enumerate}

Across these six seed-42 pairs (where 70B combines larger capacity with 4-bit NF4), repulsive ceilings delayed 4-gram repetition onset by $3.0\times$--$5.5\times$ in three settings (one avoided only short-window locks, one stayed nearly inactive, and one worsened under excess repulsion), while late-horizon repeats still occurred past $400\text{--}650$ tokens. Because KV-cache growth alters state dimensionality each step, we next isolate signed attraction--repulsion in a fixed-dimension field (Section~4) and couple it under fixed context (Section~5).

\section{Certified Chaos in Autonomous Semantic Lenia}
To classify attractors without step-wise dimension changes, we introduce a fixed-dimension autonomous abstraction. Without claiming direct equivalence to text decoding, we formulate the signed attraction--repulsion rule of Section~2 as a closed 3,072-dimensional mapping $T_{{\mathrm{v3}}}(\bm{A}) = \mathrm{clip}(\bm{A} + \Delta t\, s(\Lcal\bm{A}), 0, 1)$ for state $\bm{A} \in \Xcal = [0, 1]^{3072}$ and step size $\Delta t$, representing three semantic-role channels (\textit{target}, \textit{context}, \textit{risk}) on a $32 \times 32$ periodic torus (the ring-kernel lattice of Lenia). Here $\Lcal$ composes a normalized ring convolution kernel $K_{{\mathrm{ring}}}$ with a row-stochastic semantic coupling matrix $W$ constructed from output-head cosine geometry, and $s(U) = 2\exp(-(U-\mu)^2/(2\sigma^2)) - 1$ (without the cutoff in Eq.~(\ref{eq:growth_fn})) is evaluated at exact \texttt{binary64} decimal parameters $\mu = 0.17300517615672792$, $\sigma = 0.027859182573977948$, and $\Delta t = 0.15238478440152015$ (4-digit truncation does not preserve strict covering).

Using outward-rounded \texttt{binary64} and 100-digit decimal interval arithmetic \cite{tucker2011} (\texttt{AV3T}--\texttt{AV3W}), with analytical Jacobian-vector products matching PyTorch \texttt{autograd} within $1.78 \times 10^{-15}$, we establish:
\begin{enumerate}
\item \textbf{Compact Global Attractor:} Clipping maps bounded sets into $\Xcal$ in one step and $T_{{\mathrm{v3}}}$ is continuous, so $\Acal = \bigcap_{n \ge 0} T_{{\mathrm{v3}}}^n(\Xcal)$ is a non-empty compact strictly invariant global attractor ($T_{{\mathrm{v3}}}(\Acal) = \Acal$).
\item \textbf{Certified 1D Horseshoe:} On the homogeneous invariant subspace, $T_{{\mathrm{v3}}}$ reduces to $f(p) = \mathrm{clip}(p + \Delta t\, s(p), 0, 1)$ for scalar $p \in [0, 1]$. Outward \texttt{binary64} certificates (\texttt{AV3T}) on $I_0 = [0.1401761, 0.1535520]$ and $I_1 = [0.1996801, 0.2203154]$ verify strict covering $f(I_0), f(I_1) \supset [0.14, 0.24]$ (endpoint margins $> 3.03 \times 10^{-7}$, $7.66 \times 10^{-7}$, $4.50 \times 10^{-7}$, and $2.43 \times 10^{-8}$; min margin $2.44 \times 10^{-8}$), $|f'| \ge 1.4769 > 1$, and inactive clipping. Hence $\Acal$ contains a compact invariant Cantor subsystem $\Lambda_{{\mathrm{ch}}} \subset \Acal$ topologically conjugate to the one-sided full two-shift $\Sigma_2^+$, certifying positive topological entropy $h_{{\mathrm{top}}}(T_{{\mathrm{v3}}}|_{\Acal}) \ge \ln 2 > 0$.
\item \textbf{Repulsion Necessity vs.\ Localization:} Replacing $s$ with $s_+ = \max(0, s)$ yields a clipped map satisfying $T_+(\bm{A}) \ge \bm{A}$ componentwise for every $\bm{A} \in \Xcal$; each orbit is coordinatewise non-decreasing and bounded above by $1$, so by continuity its limit is a fixed point. However, a norm-matched uniform sham preserves the homogeneous map and $\Lambda_{{\mathrm{ch}}}$, so repulsion is mathematically necessary for chaos while spatial localization is specific to nonuniform dynamics.
\item \textbf{Finite-Horizon Support and Scope:} Beyond the 1D theorem, tangent QR integration (4,096 steps, $n = 16$ seeds) yields largest Lyapunov exponent $\lambda_1 > 0$ in $16/16$ seeds (median $+0.1097$, 95\% CI $[0.1019, 0.1146]$ vs.\ attraction-only $-0.00019$, $0/16$) and 32 positive exponents (rank-32 median $+0.0203$). Over 32,768 steps, $48/48$ nonuniform runs across 16 families showed no periodicity ($16/16$ positive LLE, median $+0.0826$). The zero-attracting box $[0, 0.11568]^{3072}$ rules out global transitivity; Sinai--Ruelle--Bowen (SRB) measures, infinite-time nonuniform chaos, and a positive-measure basin for $\Lambda_{{\mathrm{ch}}}$ are unproven.
\end{enumerate}

\section{Fixed-Context Recurrence}
To test coupled dynamics without KV-cache growth or token commitment, we evaluated a \textit{Fixed-Context Latent Recurrence} pairing a \texttt{float64} 3,072D field with Llama-3.1-8B (BF16) across \textit{happy-computer} and \textit{brain-symphony}. At step $k \in \{1, \dots, 128\}$, we enforce \texttt{past\_key\_values=None} and \texttt{use\_cache=False}, fixing sequence length at $L_0 + 1$ ($L_0$ prompt tokens plus expected embedding $\ek \in \mathrm{conv}(\Ecal) \subset \R^D$, convex hull of input embeddings $\Ecal = \{\bm{E}_v : v \in \vocab\}$):
\begin{equation}
\ek = \sum_{v \in \vocab} p_{k-1}(v)\,\bm{E}_v,
\label{eq:expected_emb}
\end{equation}
where $\bm{E}_v$ is the input embedding of token $v$ and $\bm{p}_{k-1} \in \simplex$ is the prior distribution under readout bias $\bm{b}(\bm{A}_{k-1})$ ($\Tsamp = 0.8$); here $\bm{b}(\bm{A}_k)$ maps calibrated channel-force spatial means onto fixed 3-role probe directions ($\alpha = 15$, sign-inverting \textit{risk}; retaining legacy first-subtoken \textit{brain-symphony} and multi-word \textit{risk} probes). At step $k$, $\ek$ yields base logits $\bm{z}_k$, $\bm{p}_k = \Softmax((\bm{z}_k + \bm{b}(\bm{A}_k))/\Tsamp)$, and normalized final-layer projections $q_c(k)$ (via $\bm{h}/\max(\|\bm{h}\|_2, 10^{-12})$) onto role centroids $c$; standardized by baseline mean $m_c$ and SD $d_c > 0$, $u_c(k) = \tanh((q_c(k)-m_c)/(2d_c))$ modulates $\bm{A}_{k+1,c} = \mathrm{clip}(\bm{A}_{k,c} + \Delta t\exp(0.01 u_c(k)) [F_{{\mathrm{cond}}}(\bm{A}_k)]_c, 0, 1)$ for arm force $F_{{\mathrm{cond}}}$ (FC2 full, FC3 attraction-only, FC4 uniform sham). Via total variation distance (TVD), we measure step motion $\mathrm{TVD}_{{\mathrm{step}}}(k) = \frac{1}{2}\|\bm{p}_k - \bm{p}_{k-1}\|_1$, twin separation $\mathrm{TVD}_{{\mathrm{twin}}}(k) = \frac{1}{2}\|\bm{p}_k - \bm{p}_k'\|_1$ (perturbed twin $\bm{p}_k'$; initial field RMS $10^{-7}$), and 64-step OLS slope $\lambda_{64}$ of $\ln(\max(d_k, 10^{-300})/10^{-7})$ on twin field RMS $d_k$.

\texttt{AA2} ($64$ twin pairs: $8$ seeds $\times$ $2$ tasks $\times$ $4$ arms; $17{,}154$ forward passes, $20{,}000$ bootstraps) yielded $0.0$ motion in \textbf{FC0} (frozen oracle), whereas \textbf{FC1}--\textbf{FC4} gave $0/16$ fixed points and sustained steps 65--128 $\mathrm{TVD}_{{\mathrm{step}}}$ (medians: FC1 unsteered $0.815$, FC2 $0.730$, FC3 $0.713$, FC4 $0.701$). FC2 met exploration ($16/16$) and transmission ($16/16$) criteria and exceeded FC3 in $\lambda_{64}$ (mean $+0.1421$, 95\% CI $[0.1265, 0.1573]$), whereas FC4 twin RMS reached zero on $16/16$ pairs ($10^{-300}$ log floor; $\log_{10}(\mathrm{TVD}_{{\mathrm{twin}}}+10^{-12})$ difference $+4.71$); late log-mean $\mathrm{TVD}_{{\mathrm{twin}}}$ vs.\ FC3 was non-significant ($+0.172$, 95\% CI $[-0.600, +1.273]$).

\texttt{AA4} ($32$ matched FC2--FC3 pairs, $16$ seeds $\times$ $2$ tasks, 128 steps, $20{,}000$ bootstraps; Bonferroni $\alpha = 0.025$) tested $\lambda_{64}$ and steps 65--128 $\mathrm{TVD}_{{\mathrm{twin}}}$ 90th percentile ($q_{90}$). In the preregistered 32-pair analysis, FC2 exceeded FC3 in $\lambda_{64}$ ($32/32$, mean $+0.1467$, 97.5\% CI $[0.1338, 0.1605]$) and $q_{90}$ ($30/32$, two-sided sign test $p = 2.46 \times 10^{-7}$, mean $+0.0879$). In a 16-seed sensitivity analysis, both held ($16/16$ seeds, $p = 3.05 \times 10^{-5}$; $\lambda_{64}$ 97.5\% CI $[0.1322, 0.1626]$; $q_{90}$ 95\% CI $[0.0628, 0.1193]$) in \textit{brain-symphony} ($16/16$, $+0.1436$, $p = 3.05 \times 10^{-5}$) and \textit{happy-computer} ($14/16$, $+0.0322$, $p = 4.18 \times 10^{-3}$). Secondary $q_{95}$ held ($30/32$, $16/16$ seeds, $+0.0678$), whereas the late-mean 95\% CI included zero ($9/16$ seeds, $+0.0452$, $[-0.0247, 0.1184]$).

Mathematically, for the exact real-valued FC2 map $T$ on $\Xcal_{{\mathrm{c}}} = [0, 1]^{3072} \times C$ ($C = \mathrm{conv}(\Ecal)$) with compact global attractor $\Acal^* = \bigcap_{n \ge 0} T^n(\Xcal_{{\mathrm{c}}})$ (\texttt{AA5}), channel-wise uniform states $\bm{x} \in [0, 1]^3$ and fiber $\bm{e} \in C$ form a closed forward-invariant map $(\bm{x}', \bm{e}') = (F(\bm{x}, \bm{e}), H(\bm{x}, \bm{e}))$, continuous on $[0, 1]^3 \times C$ because RMSNorm ($\varepsilon_{{\mathrm{rms}}} > 0$), projection normalization ($\max(\|\bm{h}\|_2, 10^{-12})$), $d_c > 0$, softmax, $\tanh$, and clipping exclude division by zero. Uniform enclosure $\exp(0.01 u_c) \in [\exp(-0.01), \exp(0.01)]$ on $C$ isolates LLM inference from interval verification. In rotated coordinates (\texttt{AA12}--\texttt{AA13}, depth-14 subdivision; domain $R$ and boxes in \texttt{v3.0}), disjoint 3D boxes $B_0, B_1 \subset R$ satisfy all transitions $i \to j \in \{0, 1\}^2$ over $\exp([-0.01, 0.01])$ (inactive clipping; min margins $4.49 \times 10^{-6}$ in \textit{brain-symphony}, $5.14 \times 10^{-6}$ in \textit{happy-computer}). For any word length $N$, Poincar\'{e}--Miranda on the $3N$-D residual $\Phi_n = F(\bm{x}_n, \bm{e}_n) - \bm{x}_{n+1}$ realizes every finite word; past extension and compactness transfer coded orbits into $\Acal^*$, and disjointness yields compact forward-invariant $K \subset \Acal^*$ mapping continuously onto $\Sigma_2^+$ ($h_{{\mathrm{top}}} \ge \ln 2$; 80-digit \texttt{AA14}--\texttt{AA15} vs.\ \texttt{binary64} min-margin difference $< 5 \times 10^{-17}$). This does not prove conjugacy, readout projection, necessity of language input, or chaos in BF16 or natural language.

\section{Scaling Heuristic for \texorpdfstring{$\alpha^*$}{alpha*}}
We link coupling scales ($\alpha^* = 15.0$ in 8B vs.\ $30.0$ in 70B \cite{kayama2026phase1}) to $W_1$ statistics (Table~\ref{tab:baselines_p1}) via one assumption. Under an AR(1) approximation, $\delta U_t = \Ut - \mu_0$ has expected step increment $-(1 - r_1)\,\delta U_t$, with a $1.40\times$ larger restoring rate in 70B ($1 - r_1 = 0.809$ vs.\ $0.580$). Within $\GU > 0$ (matched gain $G_0 > 0$, e.g., $G(\mu) = 1$, vs.\ $G(\Uplus) = 0$), zero-gain differentiation on a fixed prefix (Eqs.~(\ref{eq:logit_update})--(\ref{eq:softmax_proj})) gives $d\Ebb_{\pt}[\Sk]/d\alpha|_0 = G_0 \Tsamp K_{\bm{k}}^{{\mathrm{base}}}$ (unsteered $\Kfisher$). Assuming phenomenologically that one-step push $\Delta U_{{\mathrm{push}}}$ scales with $G_0 \Tsamp K_{\bm{k}}^{{\mathrm{base}}} \sigma_0$ gives:
\begin{equation}
\Delta U_{{\mathrm{push}}} \propto \alpha G_0 \, \Tsamp \, K_{\bm{k}}^{{\mathrm{base}}} \sigma_0.
\label{eq:push_rate}
\end{equation}
In Table~\ref{tab:baselines_p1} ($W_1$), $K_{\bm{k}}^{{\mathrm{base}}}$ is nearly invariant ($0.000251$ vs.\ $0.000256$, ratio $0.983$), whereas 70B has $2.65\times$ smaller $\sigma_0$ ($0.0061$ vs.\ $0.0162$). Matching one-step push ($\Delta U_{{\mathrm{push}}} = \mathrm{const}$ at fixed $G_0, \Tsamp$) yields (unrounded $2.648 \times 0.983$):
\begin{equation}
\frac{\alpha_{{\mathrm{est}}}^*(70\mathrm{B})}{\alpha^*(8\mathrm{B})} = \frac{\sigma_0(8{\mathrm{B}})\,K_{\bm{k}}^{{\mathrm{base}}}(8\mathrm{B})}{\sigma_0(70{\mathrm{B}})\,K_{\bm{k}}^{{\mathrm{base}}}(70\mathrm{B})} = \mathbf{2.60}.
\label{eq:alpha_ratio}
\end{equation}
From $\alpha^*(8\mathrm{B}) = 15.0$, this hypothesis gives $\alpha_{{\mathrm{est}}}^*(70\mathrm{B}) \approx \mathbf{39.0}$ ($2.60\times$ vs.\ $\mathbf{30.0}$; $+30\%$; direction only, with 8B FP16 vs.\ 70B NF4 and prefix tests open).

\section{Conclusion}
First, baselines showed declining normalized (but rising raw) attention entropy in 70B and Fisher sensitivity drops in both; in $3/6$ pairs, repulsion delayed 4-gram repetition by $3.0\times$--$5.5\times$ and lowered common-horizon median inertia by $16\times$--$60\times$ ($47\times$--$105\times$ in divergence windows), though excess repulsion caused alternation and late repeats persisted. Second, the 3-role field has a Cantor set conjugate to $\Sigma_2^+$ (vs.\ attraction-only fixed points); under bounded feedback, the coupled model admits $\Sigma_2^+$ as a continuous factor ($h_{{\mathrm{top}}} \ge \ln 2$), while BF16 trials showed upper-tail separation ($30/32$ pairs; $16/16$ seeds, $p = 3.05 \times 10^{-5}$) and late-mean CI including zero. Third, the heuristic reproduces the $\alpha^*$ direction and points to intermediate-layer control.

\paragraph{Code and Data Availability.}
Scripts, logs, the 8B-NF4 control, and interval certificates (\texttt{AV3T}, \texttt{AA12}--\texttt{AA15}) are archived at \url{https://github.com/y-kayama/semantic-lenia/tree/v3.0} and summarized at \url{https://y-kayama.github.io/semantic-lenia/}.

\paragraph{Declaration of Generative AI Use.}
The authors used generative AI for coding and English editing, reviewed and revised all content, and take full responsibility for this publication.


\begin{thebibliography}{99}
\bibitem{holtzman2020} A. Holtzman, J. Buys, L. Du, M. Forbes, and Y. Choi, ``The curious case of neural text degeneration,'' in \textit{Proc. Int. Conf. Learn. Represent. (ICLR)}, 2020.
\bibitem{dorin2023have} A. Dorin and S. Stepney, ``What have large-language models and generative AI got to do with artificial life?,'' \textit{Artificial Life}, vol. 29, no. 2, pp. 141--145, 2023.
\bibitem{nisioti2024text} E. Nisioti \textit{et al.}, ``From text to life: On the reciprocal relationship between artificial life and large language models,'' in \textit{Artif. Life Conf. Proc. 36 (ALIFE 2024)}, p. 39, MIT Press, 2024.
\bibitem{chan2019lenia} B. W.-C. Chan, ``Lenia: Biology of artificial life,'' \textit{Complex Systems}, vol. 28, no. 3, pp. 251--286, 2019.
\bibitem{plantec2025flow} E. Plantec \textit{et al.}, ``Flow-Lenia: Emergent evolutionary dynamics in mass conservative continuous cellular automata,'' \textit{Artificial Life}, vol. 31, no. 2, pp. 228--248, 2025.
\bibitem{liu2021dexperts} A. Liu \textit{et al.}, ``DExperts: Decoding-time controlled text generation with experts and anti-experts,'' in \textit{Proc. ACL-IJCNLP}, pp. 6691--6706, 2021.
\bibitem{krause2021gedi} B. Krause \textit{et al.}, ``GeDi: Generative discriminator guided sequence generation,'' in \textit{Findings of ACL: EMNLP}, pp. 4929--4952, 2021.
\bibitem{su2025activation} J. Su, J. Chen, H. Li, Y. Chen, L. Qing, and Z. Zhang, ``Activation steering decoding: Mitigating hallucination in large vision-language models through bidirectional hidden state intervention,'' in \textit{Proc. ACL}, pp. 12964--12974, 2025.
\bibitem{DoEtAl2025} V. D. Do, Q. H. Tran, S. Venkatesh, and H. Le, ``Dynamic steering with episodic memory for large language models,'' in \textit{Findings of ACL}, pp. 13731--13749, 2025.
\bibitem{kayama2026phase1} Y. Kayama, ``Semantic Lenia: Emergent homeostatic dynamics in large language model semantic space,'' \textit{arXiv preprint arXiv:2608.11657}, 2026.
\bibitem{xiao2024} G. Xiao, Y. Tian, B. Chen, S. Han, and M. Lewis, ``Efficient streaming language models with attention sinks,'' in \textit{Proc. Int. Conf. Learn. Represent. (ICLR)}, 2024.
\bibitem{amari2016} S.-I. Amari, \textit{Information Geometry and Its Applications}. Tokyo, Japan: Springer, 2016.
\bibitem{llama3_2024} A. Grattafiori \textit{et al.}, ``The Llama 3 herd of models,'' \textit{arXiv preprint arXiv:2407.21783}, 2024.
\bibitem{dettmers2023qlora} T. Dettmers, A. Pagnoni, A. Holtzman, and L. Zettlemoyer, ``QLoRA: Efficient finetuning of quantized LLMs,'' in \textit{Adv. Neural Inf. Process. Syst. (NeurIPS)}, vol. 36, pp. 10088--10115, 2023.
\bibitem{marwan2007} N. Marwan, M. C. Romano, M. Thiel, and J. Kurths, ``Recurrence plots for the analysis of complex systems,'' \textit{Physics Reports}, vol. 438, no. 5--6, pp. 237--329, 2007.
\bibitem{tucker2011} W. Tucker, \textit{Validated Numerics: A Short Introduction to Rigorous Computations}. Princeton, NJ, USA: Princeton Univ. Press, 2011.
\end{thebibliography}
\end{document}